\documentclass[preprint,12pt,nopreprintline]{elsarticle}
\usepackage{fix-cm}
\usepackage{amsmath,amssymb}
\usepackage{graphicx}
\usepackage{booktabs}
\usepackage{multirow}
\usepackage{xcolor}
\usepackage[section]{placeins}
\usepackage{caption}
\usepackage{subcaption}
\graphicspath{{figures/}}
\makeatletter\providecommand{\bibfont}{}\g@addto@macro\bibfont{\raggedright}\makeatother
\usepackage{etoolbox}
\makeatletter
\patchcmd{\pprintMaketitle}{\@title\par\vskip18pt}{\@title\par\vskip12pt}{}{\typeout{title patch failed}}
\patchcmd{\pprintMaketitle}{\normalsize\elsauthors}{\small\elsauthors}{}{\typeout{author patch failed}}
\patchcmd{\pprintMaketitle}{\elsaddress\par\vskip36pt}{\elsaddress\par\vskip12pt}{}{\typeout{address patch failed}}
\let\els@pprintTitle\ps@pprintTitle
\def\ps@pprintTitle{\els@pprintTitle\let\els@oddfoot\@oddfoot\def\@oddfoot{\els@oddfoot\unskip}\let\@evenfoot\@oddfoot}
\makeatother
\newcommand{\dmid}{d_{\mathrm{mid}}}
\newcommand{\dlow}{d_{\mathrm{low}}}
\newcommand{\dhigh}{d_{\mathrm{high}}}
\newcommand{\ddes}{d_{\mathrm{design}}}

\date{}

\begin{document}
\begin{frontmatter}

\title{Neural Inverse Design of Acoustic Reliefs}

\author[cdl]{Rafael~Bischof\corref{cor1}}
\ead{rabischof@ethz.ch}
\cortext[cor1]{Corresponding author.}
\author[cdl]{Matiss~Abolins}
\author[cdl]{\mbox{Chia-Wei}~Lee}
\author[cdl]{Jeremy~Chew}
\author[cdl]{Elena~B\"osch}
\author[cdl]{Yuhan~Zhang}
\author[tud]{Michael~A.~Kraus}
\author[cdl]{Siddhartha~Mishra}
\author[cdl]{Bernd~Bickel}
\affiliation[cdl]{organization={\unexpanded{ETH Z\"urich}}, country={Switzerland}}
\affiliation[tud]{organization={\unexpanded{Technische Universit\"at Darmstadt}}, country={Germany}}

\begin{abstract}
Flat walls reflect sound specularly and produce echoes that degrade music, reduce speech clarity, and make conversation tiring. Acoustic diffusers suppress these echoes with uneven surfaces that scatter sound in all directions. Because effective treatment covers large areas, diffusers must also be visually appealing. Differentiable methods have recently made the co-optimization of appearance and acoustics easier by providing gradient-based updates to the reliefs. However, they take five to six hours to optimize a single panel. Our contribution to artificial intelligence is to replace their acoustic solver with neural surrogates, which are fast and differentiable by construction, for the engineering application of designing acoustic diffusers whose appearance follows a target image or a text prompt. Trained on 50,000 reliefs from photographs and parametric shapes, an ensemble of a vision transformer, a Fourier neural operator, and a residual network predicts the diffusion of unseen reliefs with a coefficient of determination of 0.975. Backpropagating through this ensemble, combined with a neural reparameterization of the relief, nearly doubles the solver-validated diffusion of 200 held-out reliefs, from 0.31 to 0.57, in 2.5 minutes per relief on a single graphics processing unit. This speed lets us explore what would be too costly with the solver in the loop: we compare extensions from the literature, warm-start the solver from surrogate designs, and develop tiling for larger panels and design from text prompts. Finally, we 3D-print a $1 \times 1\text{ m}$ panel designed from a text prompt.
\end{abstract}

\end{frontmatter}

\clearpage
\section{Introduction}\label{sec:intro}

Much of the sound we hear in a room does not come directly from its source, but arrives after reflecting off the walls, floor, and ceiling. These reflections affect how a room sounds. Strong, mirror-like reflections from flat walls produce echoes and flutter, and make speech harder to understand. The sound environment also affects well-being. Unwanted sound disturbs sleep, causes annoyance, impairs cognitive performance, and is linked to cardiovascular disease \citep{basner2014noise}. Rooms are thus treated acoustically with two kinds of surfaces: absorbers, which convert part of the sound energy into heat, and diffusers, panels with an uneven surface that reflect sound waves in different directions. Waves reflected by features at different depths of the panel travel different distances and partly cancel each other out, which weakens echoes. A feature on the panel affects the sound only if it is not much smaller than the wavelength, which ranges from meters for low tones to centimeters for high ones. The depth and spacing of the features therefore determine the frequencies that a diffuser affects~\citep{cox2016acoustic}. Unlike absorbers, diffusers can thus remove echoes while keeping the sound energy in the room. They are commonly used in concert halls and auditoriums \citep{cox2006history}, and could improve untreated rooms at home and at work, such as living rooms and conference rooms.

\begin{figure}[!t]\centering
\includegraphics[width=\linewidth]{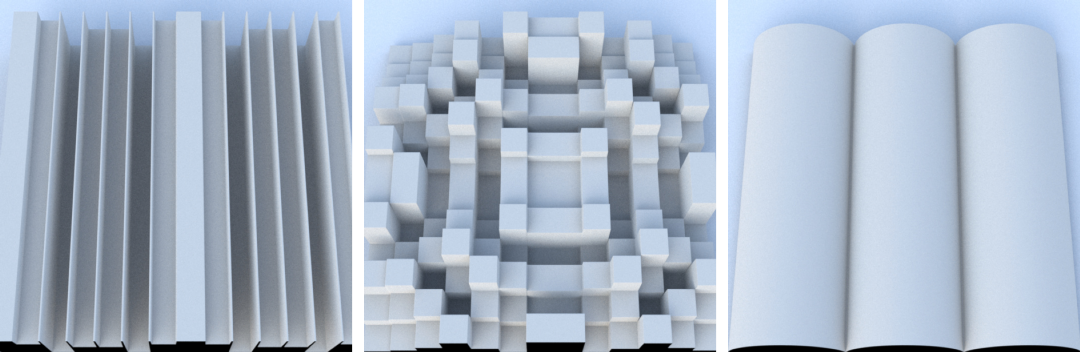}
\caption{Classical Diffusers. A Schroeder diffuser (Left), a two-dimensional version made of square blocks (Middle), and a curved diffuser made of cylindrical segments (Right)}
\label{fig:classical}
\end{figure}

\begin{figure*}[!t]\centering
\includegraphics[width=\linewidth]{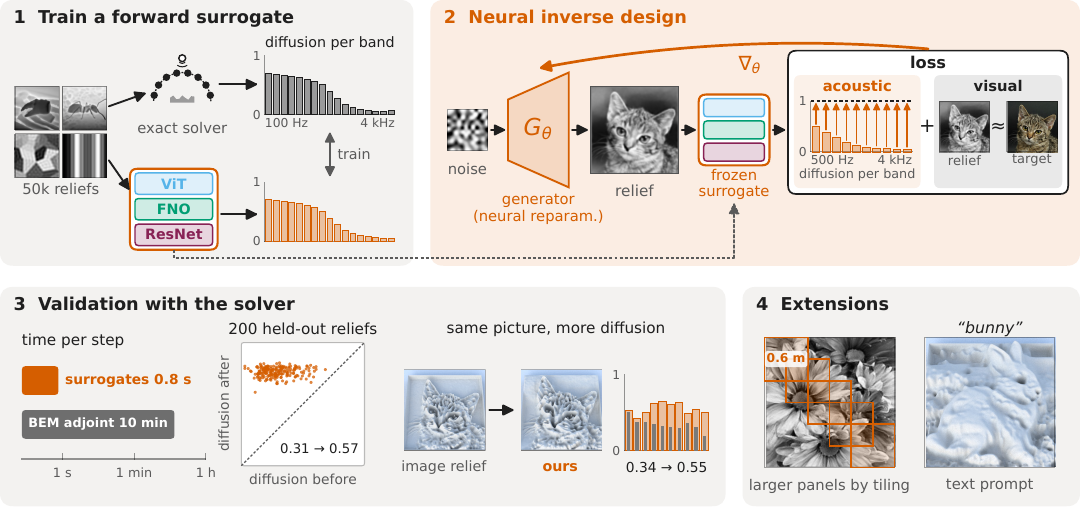}
\caption{Overview. We train an ensemble of forward surrogates on reliefs and their BEM diffusion coefficients per frequency band (1). A generator $G_\theta$ produces the relief, the frozen surrogates predict its diffusion, and an acoustic and a visual loss update $\theta$ (2). We validate every design with the BEM solver (3), here comparing a target image used directly as the height field (image relief) with its optimized version, and extend the method to larger panels and text prompts (4).}
\label{fig:pipeline}
\end{figure*}

In practice, however, interior design often treats room acoustics as an afterthought. One reason is that acoustic treatment and visual design make conflicting demands on the same surfaces \citep{cox2006history}. The classical Schroeder diffuser (Figure~\ref{fig:classical}, left), for example, is a row of wells separated by thin fins, whose depths follow a number-theoretic sequence \citep{schroeder1975diffuse}. Other diffusers, such as curved surfaces (Figure~\ref{fig:classical}, right), are optimized numerically with simulations of the scattered sound \citep{cox2016acoustic}. In both cases, the appearance of the panel follows from its acoustic design, and since diffusers must cover a large part of a wall to be effective, this appearance dominates the room. A designer who wants a wall to have a certain visual appearance can only shape a relief by hand, simulate its diffusion, and repeat, without knowing how to improve it.

\citet{chew2025acoustic} recently addressed this problem with Acoustic Reliefs. They combine a differentiable boundary element method (BEM) solver with a differentiable renderer, and optimize the height field of a relief panel so that it resembles a desired image while diffusing sound. The solver, validated against commercial software and physical measurements, computes the full sound field scattered by the panel, which is computationally expensive \citep{chew2025acoustic}. Furthermore, since the solver runs inside the optimization loop, each step not only requires a solve of the scattering problem to obtain the diffusion of the current relief, but also an adjoint problem of the same size to obtain the gradient. Evaluating the diffusion of a single $0.6\times0.6\,$m panel over all 17 third-octave bands from 100\,Hz to 4\,kHz takes about 15 minutes on 16 CPU cores. With the code and settings released by \citet{chew2025acoustic}, the 500 optimization iterations for one panel take 5 to 6 hours.

This cost has two consequences. First, design is not interactive. A designer who wants to try a different visual design, panel size, or appearance-acoustics trade-off waits hours for each result. Second, it limits how far we can explore the method itself. Each configuration of loss weights, parameterization, iteration count, or extensions costs hours of computation to evaluate, so only a few configurations can be tested. Better settings, and useful extensions, for example larger panels, or other forms of guidance such as text, may therefore have remained unexplored.

In this work, we replace the solver in the design loop with neural surrogates. Neural networks trained on simulation data are a common replacement for expensive physics solvers in inverse design \citep{peurifoy2018nanophotonic,li2021fno}. Once trained, a surrogate predicts the diffusion of a new relief in a fraction of a second, and the gradient with respect to the heights of the relief follows from backpropagation. This shortens the design process of a panel from hours to minutes, and makes it affordable to explore the configurations of the method itself.

We make three contributions. First, we build a dataset of 50k relief height fields, derived from photographs and from parametric pattern families, together with their diffusion coefficients in the 17 third-octave bands from 100\,Hz to 4\,kHz (Section~\ref{sec:dataset}). On this dataset, we train a vision transformer (ViT) \citep{dosovitskiy2021vit}, a Fourier neural operator (FNO) \citep{li2021fno}, and a residual network (ResNet) \citep{he2016resnet}. Their ensemble predicts the mean diffusion coefficient of held-out reliefs with $R^2=0.975$ (Section~\ref{sec:surrogates}). Second, we show that backpropagating through this ensemble, combined with a neural reparameterization of the relief \citep{hoyer2019neural}, designs reliefs that nearly double the diffusion of 200 held-out reliefs, from $0.31$ to $0.57$, in about 2.5 minutes per relief on a single GPU (Section~\ref{sec:inverse}), and show that these geometries are effective initializations for a hybrid optimization with the BEM-solver (Section~\ref{sec:hybrid}). Third, we use the speed of the surrogates to explore what would be too costly with the solver in the loop. We compare extensions from the literature, from large-step preconditioning \citep{nicolet2021large} to ensembles with a disagreement penalty \citep{lakshminarayanan2017ensembles} and adaptive loss balancing \citep{chen2018gradnorm} (Section~\ref{sec:config}), develop a tiling method that designs panels of arbitrary size (Section~\ref{sec:tiling}), and explore the design of reliefs from text prompts by optimizing the starting noise of a text-to-image diffusion model \citep{benhamu2024dflow,eyring2024reno} (Section~\ref{sec:semantic}). Combining tiling and text prompts, we design a $1\,$m panel and prepare it for 3D printing (Section~\ref{sec:fabrication}). Figure~\ref{fig:pipeline} summarizes the approach, and every design in this paper is validated with a BEM solver.

\section{Related work}\label{sec:related}

\subsection{Acoustic diffusers}
Modern diffuser designs originate with \citet{schroeder1975diffuse}, who arranged rigid wells of varying depth according to number-theoretic sequences so that reflected phase shifts scatter sound predictably. Subsequent work moved beyond fixed sequence formulas by refining well and curved profiles through numerical optimization with black-box acoustic solvers \citep{cox2016acoustic}. Data-driven methods later accelerated this parametric search: \citet{kurowski2021rl} tuned Schroeder well depths via reinforcement learning on finite-difference time-domain simulations, while \citet{wu2023multifidelity} used a multi-fidelity convolutional surrogate to homogenize scattering from a parameterized acoustic metasurface. Because these approaches optimize low-dimensional parameters for acoustic criteria alone, they offer no control over visual appearance.

Jointly steering broadband scattering and arbitrary surface imagery requires gradients with respect to dense relief geometry. \citet{chew2025acoustic} enabled visual-acoustic co-optimization by coupling a differentiable renderer with an adjoint boundary element solver for the three-dimensional Helmholtz equation on a sound-hard panel. In parallel, \citet{hipperson2026jaxbem} implemented an acoustic boundary element solver in JAX that supplies shape sensitivities for gradient-based geometry optimization directly through automatic differentiation. Both methods, however, retain the boundary element solver inside the optimization loop. Every iteration therefore requires full wave-scattering solves across frequencies, which precludes interactive design and restricts panel dimensions. We instead move the solver out of the loop and restrict its role to offline dataset generation, physical validation, and warm-started refinement, while executing inverse optimization through fast neural surrogates.

\subsection{Neural surrogates for inverse design}
Replacing expensive numerical solvers, or computationally intensive components within them, has motivated surrogate modeling across engineering physics. In fluid dynamics, deep networks approximate steady flow fields \citep{guo2016cnn,thuerey2020rans}, while mixture-of-experts and probabilistic surrogates accelerate structural analysis \citep{kraus2024strengthlab,kuhn2025predictive}. In acoustics, neural predictors similarly evaluate wave scattering and three-dimensional sound propagation at interactive rates \citep{fan2020scattering,tang2021scattering,borreljensen2024sound}. Whereas standard architectures operate on fixed discretizations, neural operators learn mappings between infinite-dimensional function spaces for parametric partial differential equations \citep{lu2021deeponet,li2021fno}. Recent studies pair Fourier neural operators with boundary element formulations for parametric acoustic wave analysis \citep{li2025bfno} and constrain operator sensitivities so input gradients match the accuracy of forward predictions \citep{scfno2025}.

For inverse design, learned models follow two distinct paradigms. The first learns an amortized inverse mapping from target performance directly to geometry and produces candidates in a single pass or sampling run. Because distinct geometries can yield nearly identical physical responses, direct inversion is ill-posed. Tandem networks resolve this non-uniqueness by training an inverse predictor through a frozen forward surrogate across photonics, acoustic metasurfaces, and truss metamaterials \citep{liu2018tandem,li2022diffuse,bastek2022inverting}. To represent full one-to-many design distributions instead of a single mode, generative latent-variable models have been widely adopted. Generative adversarial networks synthesize acoustic metamaterials \citep{gurbuz2021gan} and structural topologies \citep{nie2021topologygan}, while conditional variational autoencoders provide structured latent spaces for conceptual bridge design \citep{balmer2024bridges} and non-parametric acoustic resonators and metamaterials \citep{eaai2025dualvae,dedoncker2025generative}. Iterative denoising diffusion models further scale conditional generation to topology optimization \citep{maze2023topodiff}, while open-source toolboxes make both forward and generative inverse workflows accessible to practitioners \citep{maissen2025aixd}. Despite fast inference, amortized inverse models fix the design parameterization and objective during training. Introducing new goals at design time, such as matching an arbitrary target image, following a text prompt, or tiling larger panels, would require retraining.

The second paradigm trains differentiable surrogates strictly on the forward problem and optimizes designs at test time via backpropagation, as demonstrated in nanophotonics \citep{peurifoy2018nanophotonic}, neural-adjoint metamaterial benchmarks \citep{ren2020benchmarking}, acoustic absorbers \citep{baali2023acoustic}, and urban wind comfort \citep{perini2026windinet}. Since the surrogate models only the physics, the objective can be changed post hoc, which we utilize to define a tiling objective over overlapping windows and to condition the design on text prompts instead of target images.

Our approach builds on this test-time optimization paradigm. Optimizing inputs directly through a neural network, however, can exploit surrogate errors in out-of-distribution regions, a failure mode analyzed in offline model-based optimization \citep{trabucco2021coms}. Building on deep ensembles \citep{lakshminarayanan2017ensembles} and neural reparameterization \citep{hoyer2019neural}, we mitigate this exploitation by combining diverse surrogate architectures with convolutional and generative priors, and we verify every final design with the boundary element solver.

\section{Dataset}\label{sec:dataset}

\begin{figure}[htb]\centering
\includegraphics[width=\linewidth]{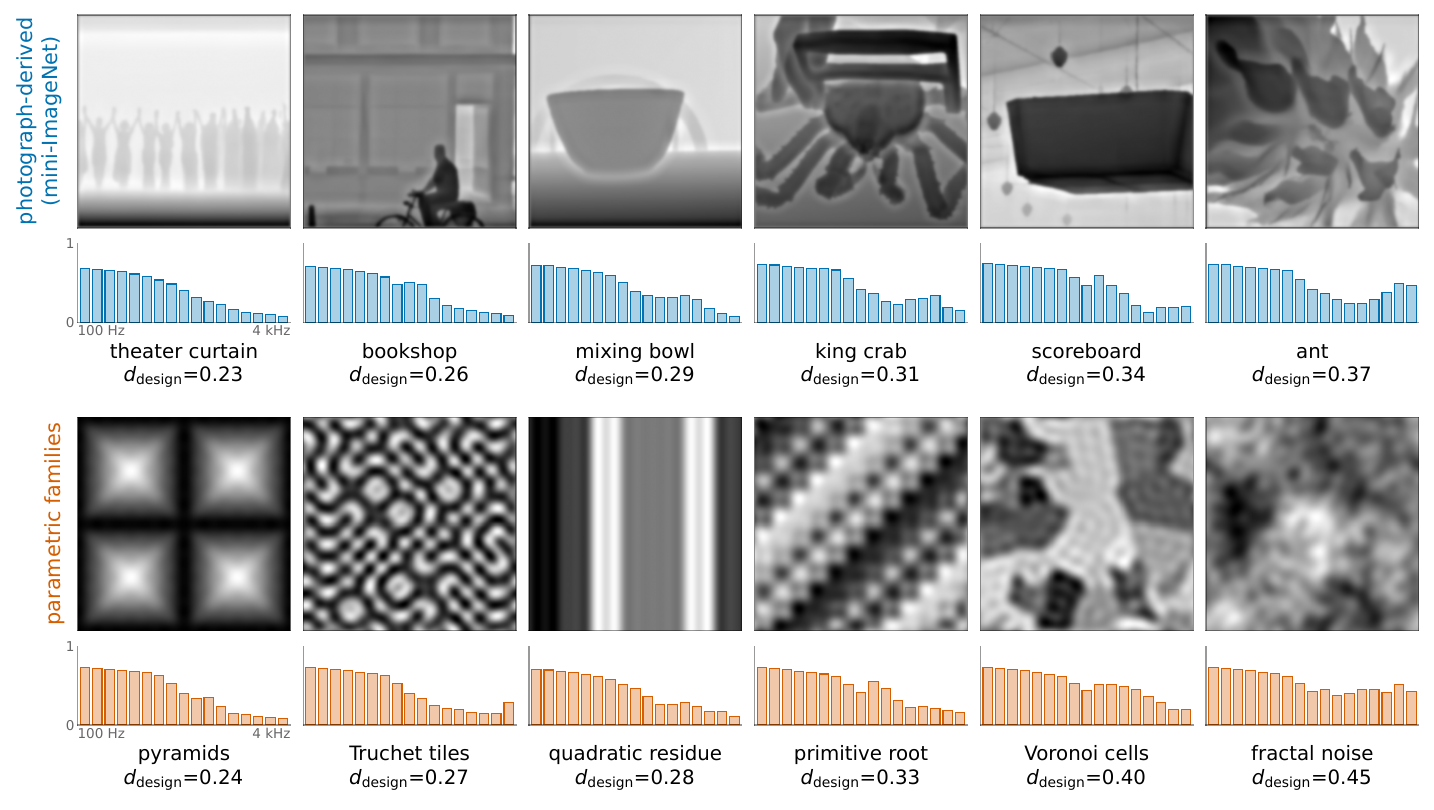}
\caption{Dataset Examples. Photograph-derived reliefs (Top) and reliefs from six parametric families (Bottom) as height maps, each with its diffusion coefficient per band below.}
\label{fig:dataset}
\end{figure}

To train the surrogates, we build a dataset of 50k relief height fields and their diffusion coefficients (Figure~\ref{fig:dataset}). We started with 33k reliefs derived from photographs randomly sampled from the 100 classes of mini-ImageNet \citep{vinyals2016matching}. Since a single photograph does not determine a unique height field, we combine two cues. We estimate depth with Depth Anything V2 \citep{depthanything2024}, compute a bas-relief by compressing the image gradients and integrating them back \citep{weyrich2007bas}, and blend the two reliefs into a single heightmap.

\begin{figure}[!htbp]\centering
\includegraphics[width=.6\linewidth]{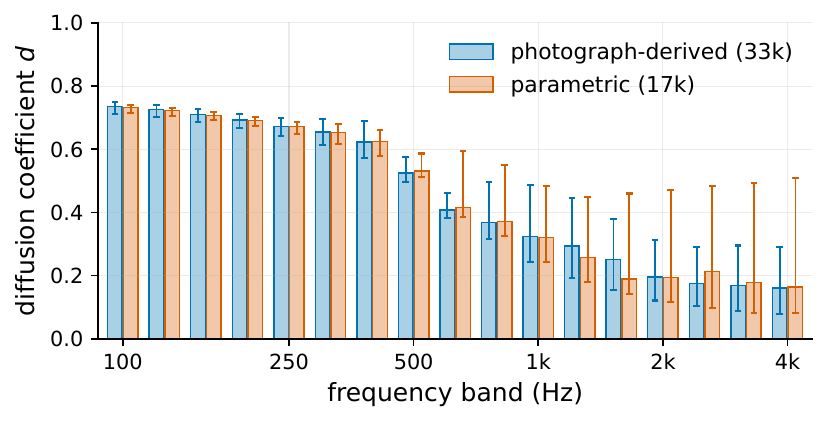}
\caption{Label Statistics. The median diffusion coefficient per band for the photograph-derived and parametric reliefs, with whiskers spanning the 10th to 90th percentiles.}
\label{fig:labels}
\end{figure}

Few of these photograph-derived reliefs diffuse well at high frequencies (Figure~\ref{fig:labels}). We therefore added 17k parametric reliefs from 29 families, including classical diffusers built from number-theoretic sequences, such as quadratic residue and primitive root diffusers in one or two dimensions \citep{cox2016acoustic}, periodic patterns such as sinusoids and Truchet tiles, geometric primitives such as pyramids and half-cylinders, and random fields such as Perlin noise, Voronoi cells and fractal noise. Each relief is generated by sampling the parameters of its family and low-pass filtered to at most 14 cycles per panel, so that the shortest period, $4.3\,$cm, is half the wavelength at 4\,kHz.

We store every height field as $256\times256$ pixels and show it as a grayscale height image, with bright pixels protruding. The BEM solver requires a closed surface, so we model each panel as a rigid box of $0.6\times0.6\times0.15\,$m, meshed with flat triangles, with the relief on the top face. We stretch the heights to $\pm7\,$cm and displace every vertex of the top face by the height at its position, interpolated bilinearly between the four nearest pixels, since the vertices do not coincide with the pixel grid. On top of the box, the triangles have edges of about $1\,$cm, so that the wavelength of the highest frequency we evaluate is about seven times the edge length. We then compute the scattered field with the BEM solver of \citet{chew2025acoustic} for a source 100\,m above the box, evaluating each of the 17 third-octave bands from 100\,Hz to 4\,kHz at three frequencies: its center frequency and the lower and upper limits of the band. As in their work, 1297 receivers lie on a hemisphere of 50\,m radius, at steps of $5^\circ$ in elevation and azimuth, and contribute equally to the diffusion coefficient. Simulating one relief takes about 15 minutes on 16 CPU cores, so labeling the whole dataset costs about 200k core-hours. We split the dataset into 70\,\% training, 15\,\% validation and 15\,\% test data, stratified by source.

\paragraph{Diffusion metric}\label{sec:metric}
The diffusion coefficient $d$ \citep{iso17497} measures how evenly a surface scatters sound over the receivers. Following \citet{chew2025acoustic}, we compute it per third-octave band from the level
\begin{equation}
y_i=\Big(\sum_{f}|p_i(f)|\Big)^2
\label{eq:level}
\end{equation}
at each of the $n$ receivers, where $p_i(f)$ is the scattered pressure at receiver $i$, and the sum runs over the three frequencies $f$ of the band. The diffusion coefficient is then
\begin{equation}
d = \frac{\big(\sum_{i=1}^{n} y_i\big)^2 - \sum_{i=1}^{n} y_i^2}{(n-1)\sum_{i=1}^{n} y_i^2},
\label{eq:diffusion}
\end{equation}
which is close to 0 when the reflected sound is concentrated in one direction and equals 1 for perfectly uniform scattering. At low frequencies, where the wavelength approaches or exceeds the width of the panel, the relief has little influence on $d$. Across the dataset, the standard deviation of $d$ per band stays between $0.016$ and $0.042$ up to 500\,Hz, and then grows from $0.061$ at 630\,Hz to $0.096$ at 1\,kHz and to $0.10$--$0.13$ above (Figure~\ref{fig:labels}). We therefore design for and report $\ddes$, the mean of $d$ over the ten design bands from 500\,Hz to 4\,kHz, and report $\dlow$ (100--400\,Hz) only as a control. Except where we show the surrogates' own predictions (Figures~\ref{fig:forward} and~\ref{fig:budget}), every coefficient in this paper is computed by the BEM solver. 

\section{Neural surrogates}\label{sec:surrogates}

The surrogates map a normalized height field to its 17 band coefficients. We compare architectures from computer vision and from scientific machine learning: a vision transformer (ViT-S/16) \citep{dosovitskiy2021vit}, a ResNet-50 \citep{he2016resnet}, a convolutional network (VGG-11-BN) \citep{simonyan2015vgg} and a Fourier neural operator (FNO) \citep{li2021fno}, whereby the vision models are initialized with ImageNet-pretrained weights. The FNO uses four Fourier layers with 64 channels and 24 modes per dimension, followed by pooling to $4\times4$ and a small fully connected head. Since the Fourier layers treat their input as periodic, which would connect opposite edges of the panel, we pad each relief with zeros by 10\,\% of its width on every side, as the original implementation of \citet{li2021fno} does for non-periodic inputs. Each model ends with a sigmoid to ensure each predicted coefficient lies between 0 and 1. We train with the mean squared error (MSE) over all 17 bands, using AdamW \citep{loshchilov2019adamw} for the ViT and the FNO and Adam \citep{kingma2015adam} for the other models, with an initial learning rate of $10^{-4}$ ($5\cdot10^{-4}$ for the FNO), a weight decay of $10^{-4}$ ($10^{-3}$ for the ViT), and batches of 64 reliefs (16 for the VGG and 8 for the FNO). We reduce the learning rate on plateau (factor 0.5, patience of 5 epochs) and train for at most 60 epochs with early stopping (patience of 15 epochs). On two GPUs, training takes about 1.7 hours for the ViT, 1.8 hours for the ResNet, and 6.5 hours for the VGG. The FNO, which is the slowest to train, is limited to 12 hours on one GPU, in which it completes 41 epochs. We also combine the ViT, the ResNet, and the FNO into an ensemble that averages their predictions. Unlike the deep ensembles of \citet{lakshminarayanan2017ensembles}, which train the same architecture from different random initializations, this ensemble is heterogeneous.

\begin{figure}[!htbp]\centering
\includegraphics[width=\linewidth]{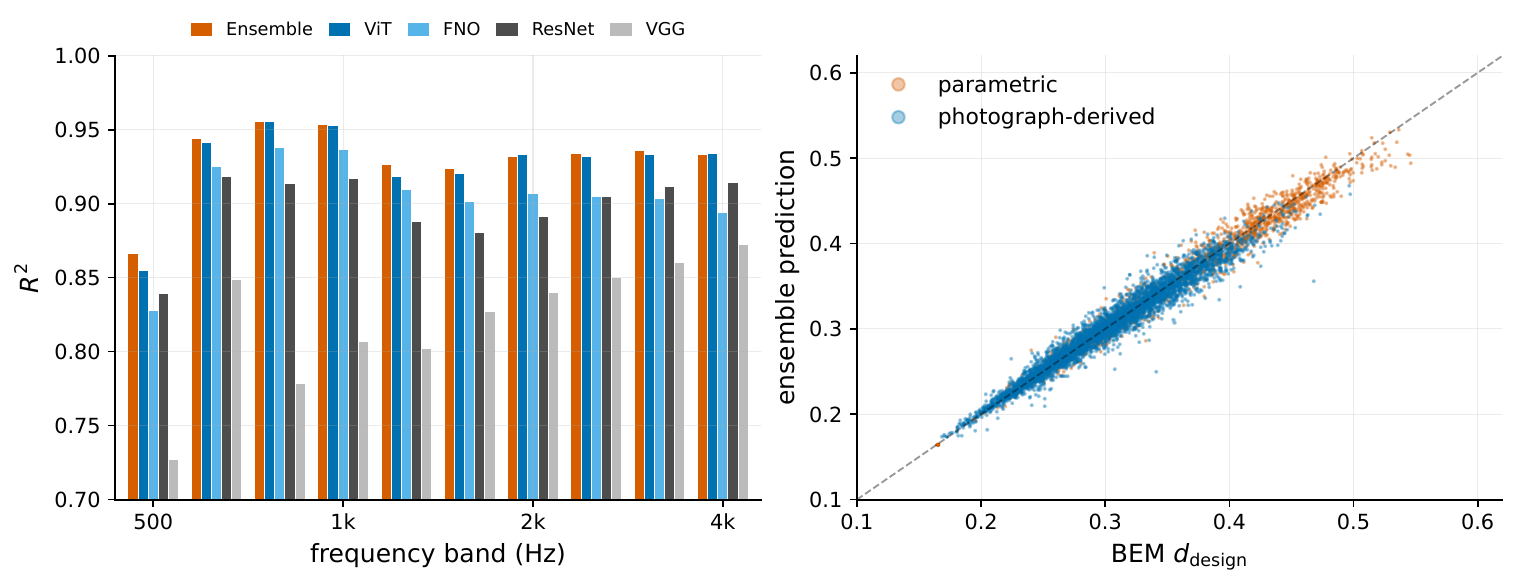}
\caption{Forward Accuracy. $R^2$ score for each surrogate per design band (Left) and the ensemble's prediction of $\ddes$ against the BEM value for each test relief (Right).}
\label{fig:forward}
\end{figure}

Table~\ref{tab:surrogates} and Figure~\ref{fig:forward} show that the surrogates predict the diffusion coefficients accurately. The ensemble has the lowest MSE and the highest $R^2$, closely followed by the ViT, which reaches the same MAE, while the VGG clearly falls behind ($R^2=0.821$) despite having significantly more parameters, which is why we do not include it in the ensemble. For $\ddes$ itself, the ensemble reaches $R^2=0.975$, and only 8 of the 7{,}518 test reliefs miss it by more than $0.05$. Test accuracy, however, is not all that matters for design. An optimizer searches for inputs that cause a model to overestimate diffusion. Combining models with different architectures reduces these errors, as distinct models rarely fail on the same inputs (Section~\ref{sec:config}).

\begin{table}[!htbp]
\centering\small
\caption{Surrogate Accuracy. Errors on the test set over the design bands, with the MSE in units of $10^{-4}$.}
\label{tab:surrogates}
\begin{tabular}{lrrrrrr}
\toprule
Model & Params & MSE & MAE & $R^2$ & \multicolumn{2}{c}{MSE by source} \\
\cmidrule(lr){6-7}
 & & & & & photo & parametric \\
\midrule
ViT-S/16   & 21.5\,M  & 6.4 & \textbf{0.0149} & 0.927 & 6.7 & 5.9 \\
FNO        & 10.5\,M  & 8.8 & 0.0180 & 0.905 & 9.1 & 8.2 \\
ResNet-50  & 23.6\,M  & 9.3 & 0.0194 & 0.898 & 9.8 & 8.3 \\
VGG-11-BN  & 128.8\,M & 15.6 & 0.0276 & 0.821 & 15.5 & 15.9 \\
Ensemble   & 55.6\,M  & \textbf{6.2} & \textbf{0.0149} & \textbf{0.930} & \textbf{6.5} & \textbf{5.7} \\
\bottomrule
\end{tabular}
\end{table}

\section{Surrogate-driven inverse design}\label{sec:inverse}

With the surrogates in place, we can design reliefs by backpropagating through them. A surrogate maps a height field $h\in[0,1]^{256\times256}$ to its prediction $\hat d_b(h)$ of the diffusion coefficient in each frequency band $b$. To make the relief scatter sound as evenly as possible, we penalize the deviation of the predicted coefficient from 1, the value for perfectly uniform scattering, in every band of the set $\mathcal{B}$ of the ten design bands from 500\,Hz to 4\,kHz (Section~\ref{sec:metric}), and minimize
\begin{equation}
L_{\mathrm{ac}}(h) = \frac{1}{|\mathcal{B}|}\sum_{b\in\mathcal{B}} \big(1-\hat d_b(h)\big)
\label{eq:loss}
\end{equation}
over $h$ with Adam, starting from an initial relief. Since the sigmoid output of the surrogates never exceeds 1, no term of the sum is negative. Each iteration costs one forward and one backward pass through the surrogate, which takes under a second on a single GPU.

This section is split into three parts. We first determine how many iterations are useful (Section~\ref{sec:horizon}). We then compare extensions of the basic scheme and evaluate the resulting configuration on 200 held-out reliefs (Section~\ref{sec:config}). Finally, we add the appearance of a target image (Section~\ref{sec:cooptim}).

\subsection{Iteration budget}\label{sec:horizon}

\begin{figure}[!htbp]\centering
\includegraphics[width=.7\linewidth]{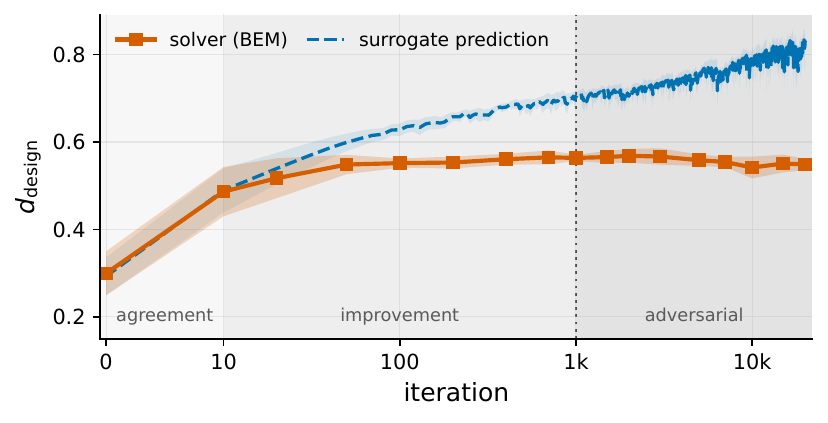}
\caption{Iteration Budget. We optimize the ten validation reliefs and plot $\ddes$ as predicted by the ensemble (dashed) and computed by the BEM solver (solid), with 95\,\% confidence intervals over the ten reliefs. The shaded backgrounds mark the three phases of the optimization, and the dotted line marks the budget of 1000 iterations used in all following experiments.}
\label{fig:budget}
\end{figure}

An optimizer can push a relief towards inputs on which the surrogates overestimate diffusion, so more iterations do not necessarily give better reliefs. We therefore look for the number of iterations after which the actual diffusion, as computed by the solver, stagnates or even deteriorates. To this end, we take ten diverse reliefs from the test split of the dataset, five photograph-derived and five parametric. Since we base all design decisions in this section on them, we refer to them as validation reliefs, and keep 200 further test reliefs for the final evaluation (Section~\ref{sec:config}). We optimize the validation reliefs for 20{,}000 iterations with the acoustic loss alone, the ensemble, and a neural reparameterization (Section~\ref{sec:config}), and validate them with the BEM solver at intermediate iterations (Figure~\ref{fig:budget}). The optimization goes through three phases. In the \emph{agreement phase}, during the first 10 iterations, the prediction of the ensemble and the diffusion computed by the solver agree closely, and both rise from $0.30$ to $0.49$. In the \emph{improvement phase}, up to about 1000 iterations, both keep rising, but the actual diffusion rises much more slowly than predicted and levels off at $0.564$, while the prediction reaches $0.70$. In the \emph{adversarial phase} beyond that, the prediction keeps rising, while the actual diffusion barely improves and, beyond about 3000 iterations, even decreases slightly. This gap is expected, since neural networks are vulnerable to gradient-based optimization of their inputs, which finds small changes that alter a network's output without a matching change in the quantity it predicts, as in adversarial examples \citep{szegedy2014intriguing}. We therefore use $N^\star=1000$ iterations, the end of the improvement phase, in all following experiments, except if stated otherwise.

\subsection{Ablation of optimization components}\label{sec:config}

The literature offers several extensions of the basic scheme of Equation~\eqref{eq:loss}. \emph{Large steps} \citep{nicolet2021large} precondition the gradient on the heights with a Laplacian, so that each step changes the relief smoothly rather than pixel by pixel. A \emph{neural reparameterization} (NR) \citep{hoyer2019neural}, which builds on the deep image prior \citep{ulyanov2018dip} and the observation that the structure of a convolutional network acts as a prior on its output, generates the height field with a small convolutional network, $h=G_\theta(z)$, which upsamples a fixed random tensor $z$, and optimizes the network weights $\theta$ instead of the pixels. Before the optimization, $\theta$ is fitted in 300 steps so that $G_\theta(z)$ reproduces the initial relief. An \emph{ensemble} \citep{lakshminarayanan2017ensembles} replaces the single surrogate with the mean of the predictions $\hat d_{m,b}(h)$ of $M$ surrogates, $\hat d_b(h)=\frac{1}{M}\sum_{m=1}^{M}\hat d_{m,b}(h)$. Building on the ensemble, a \emph{disagreement penalty} adds the variance of the $M$ predictions to the loss to steer the optimizer away from reliefs on which the surrogates disagree. Finally, \emph{GradNorm} \citep{chen2018gradnorm} adapts the weights of the bands during the optimization so that all bands improve at a similar rate. It was designed to balance the losses of multi-task networks by the norms of their gradients with respect to shared network weights. Since we optimize an input, we take these norms with respect to the height field instead.

We compare these extensions on the ten validation reliefs of Section~\ref{sec:horizon}, each optimized with three random seeds for $N^\star=1000$ iterations with the acoustic loss alone, which amounts to 330 optimization runs, each validated with the BEM solver. We average the seeds within each relief, and test differences over the ten reliefs with a paired Wilcoxon signed-rank test. A small $p$, conventionally below $0.05$, means that one configuration is consistently better across the reliefs. With ten reliefs, the smallest possible value, $p=0.002$, means that all ten favor the same configuration.  Each parameterization uses its own learning rate: $0.03$ for the pixels, $175$ for large steps (with a Laplacian weight of 150 in the parameterization of \citet{nicolet2021large}) and $10^{-3}$ for the network weights $\theta$ of NR. Table~\ref{tab:arms} summarizes the results.

\begin{table}[!htbp]
\centering\small
\caption{Ablation of Optimization Components. Mean diffusion coefficient per frequency region of the ten validation reliefs (higher is better), each optimized with three seeds for 1000 iterations with the acoustic loss alone. $p$: paired Wilcoxon signed-rank test against Ensemble + NR over the ten reliefs. The last three rows extend Ensemble + NR. NR: neural reparameterization.}
\label{tab:arms}
\begin{tabular}{lccccc}
\toprule
 & $\dlow$ & $\dmid$ & $\dhigh$ & $\ddes$ & $p$ \\
 & \scriptsize 100--400\,Hz & \scriptsize 500--1250\,Hz & \scriptsize 1.6--4\,kHz & \scriptsize 0.5--4\,kHz & \\
\midrule
initial relief                                 & 0.680 & 0.375 & 0.216 & 0.295 & \\
\midrule
ResNet                                         & 0.671 & 0.375 & 0.226 & 0.300 & 0.002 \\
ResNet + large steps                           & 0.673 & 0.475 & 0.474 & 0.475 & 0.002 \\
ResNet + NR                                    & 0.679 & 0.561 & 0.537 & 0.549 & 0.064 \\
\midrule
Ensemble                                       & 0.681 & 0.476 & 0.474 & 0.475 & 0.002 \\
Ensemble + large steps                         & 0.676 & 0.526 & 0.544 & 0.535 & 0.002 \\
Ensemble + NR                                  & 0.683 & 0.572 & \textbf{0.558} & $\mathbf{0.565}$ & --- \\
\midrule
ViT + NR                                       & 0.690 & 0.557 & 0.540 & 0.548 & 0.014 \\
FNO + NR                                       & 0.678 & 0.581 & 0.546 & 0.564 & 0.70 \\
\midrule
\quad + disagreement penalty           & 0.682 & 0.570 & 0.551 & 0.560 & 0.32 \\
\quad + GradNorm                       & 0.688 & \textbf{0.592} & 0.532 & 0.562 & 0.49 \\
\quad + penalty + GradNorm             & 0.688 & 0.580 & 0.545 & 0.562 & 0.77 \\
\bottomrule
\end{tabular}
\end{table}

The parameterization has the largest effect (Table~\ref{tab:arms}). With the ResNet, optimizing the pixels directly barely changes the diffusion, from $0.295$ to $0.300$, while large steps raise $\ddes$ to $0.475$ and NR to $0.549$. The ensemble makes the simpler parameterizations considerably more effective. It lifts direct pixel optimization to $0.475$ and large steps to $0.535$, which suggests that the gradient of a single network with respect to individual pixels is a poor guide, and that averaging several networks makes it more reliable. With NR, however, every surrogate works well ($0.548$ to $0.565$), and with the ensemble, NR stays clearly ahead of the two other parameterizations ($p=0.002$). Among the surrogates, the ensemble outperforms the ViT on 9 of the 10 reliefs ($p=0.014$) and is on par with the FNO ($0.564$, $p=0.70$), although the forward predictions of the FNO are less accurate than those of the ViT (Table~\ref{tab:surrogates}). Forward accuracy therefore does not necessarily predict how well a surrogate serves inverse design.

The disagreement penalty and GradNorm do not improve the result. Alone or together, they change $\ddes$ by $-0.003$ to $-0.005$, and none of these differences is significant ($p\geq0.32$), so we do not adopt them.

For the remainder of the paper, we therefore use the ensemble of the ViT, the FNO and the ResNet with NR, the acoustic loss on the design bands, Adam with a learning rate of $10^{-3}$, and $N^\star=1000$ iterations.

\begin{figure}[!htbp]\centering
\includegraphics[width=0.8\linewidth]{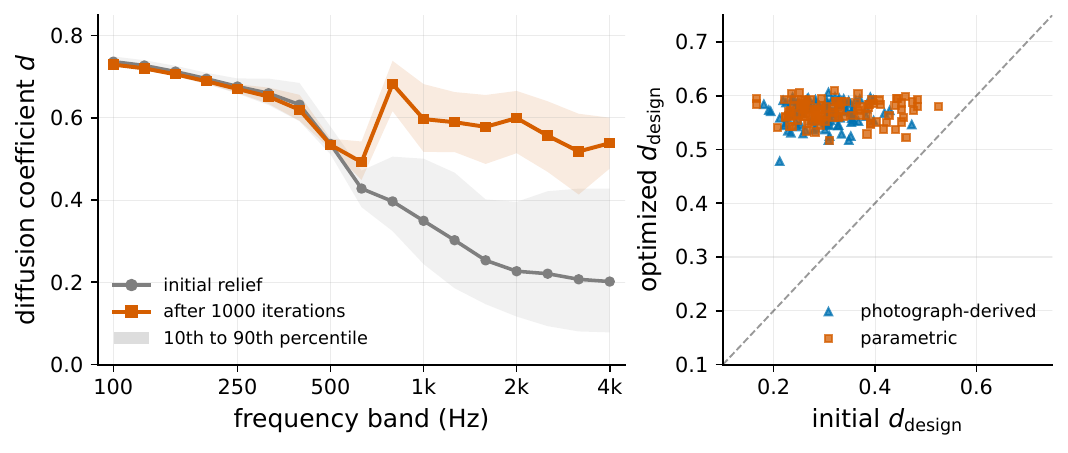}
\caption{Held-out Evaluation. We optimize 200 held-out reliefs for 1000 iterations, and plot their mean diffusion coefficient per band before and after, with the 10th to 90th percentiles shaded (Left), and the optimized against the initial $\ddes$ of each relief (Right).}
\label{fig:beforeafter}
\end{figure}

To evaluate this configuration, we optimize 200 further test reliefs, 100 photograph-derived and 100 parametric, none of which were used above, and validate each before and after with the BEM solver. On a single GPU, each design takes about 2.5 minutes, including loading the surrogates and fitting the generator of NR to the initial relief. Every relief improves, and $\ddes$ nearly doubles on average, from $0.31$ to $0.57$, for photograph-derived and parametric reliefs alike. The gain covers every band from 630\,Hz up, while the bands below 500\,Hz, which the loss ignores, stay almost unchanged (Figure~\ref{fig:beforeafter}, left). The optimized value lies between $0.48$ and $0.61$ for every relief and is nearly independent of the starting point (Figure~\ref{fig:beforeafter}, right), meaning that the weakest reliefs gain the most.

The gain also holds for the normalized diffusion coefficient $d_n=(d-d_{\mathrm{flat}})/(1-d_{\mathrm{flat}})$ of ISO 17497-2 \citep{iso17497}, which corrects for the size of the panel by comparing it with a flat plate of the same size: averaged over the design bands, $d_n$ rises from $0.12$ to $0.43$. Within our dataset, the most diffusive of the 50k reliefs reaches $\ddes=0.564$, and the best classical diffuser among them, a two-dimensional primitive root diffuser of the same depth, only $0.354$. On average, the optimization therefore brings a relief to the diffusion of the best relief in the dataset.

\begin{figure}[!htbp]\centering
\includegraphics[width=\linewidth]{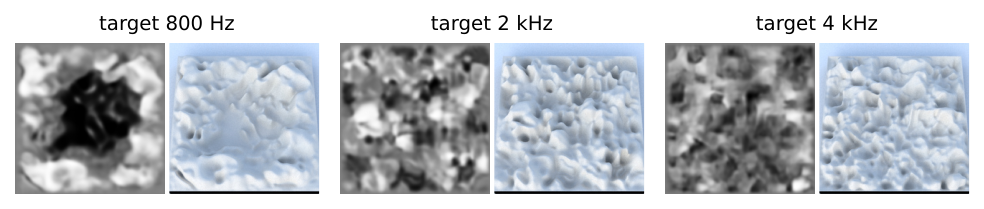}
\caption{Single-band Targets. We optimize a flat $0.6\times0.6\,$m panel for the diffusion of a single frequency band with the acoustic loss alone, and show the height image (Left, bright = protruding) and a render (Right) of each result. }
\label{fig:freqtarget}
\end{figure}

Figure~\ref{fig:freqtarget} illustrates what acoustics-only optimization does to a relief. From a flat start, we optimize the loss for one frequency band at a time and estimate the typical feature spacing from the power spectrum of the relief. Optimizing for 800\,Hz produces large features, about 21\,cm apart, while optimizing for 2 or 4\,kHz produces finer features, about 11\,cm apart, in line with the shorter wavelengths.

\subsection{Appearance co-optimization}\label{sec:cooptim}

So far, we have optimized for acoustics alone, which leaves the appearance unconstrained. We therefore add a visual loss that makes the relief resemble a target image, which turns the design into a multi-objective optimization.

Following \citet{chew2025acoustic}, we compare the relief with the target image in two ways: a texture loss $L_{\mathrm{tex}}$, defined as the distance between the CLIP features \citep{radford2021clip} of the height image of the relief and of the target, and a render loss $L_{\mathrm{ren}}$, defined as the same distance between renders of the relief and renders of a flat panel textured with the target, from five viewpoints, one from above and four at $45^\circ$. As \citet{chew2025acoustic} do, we measure the distance as the mean squared difference between the activations of an intermediate layer of the CLIP ViT-B/32 model, and render with Mitsuba~3 \citep{jakob2022mitsuba}. The full objective is
\begin{equation}
L(h) = \lambda_{\mathrm{ac}}\, L_{\mathrm{ac}}(h) \;+\; \lambda_{\mathrm{vis}}\,\big[L_{\mathrm{tex}}(h) + 0.8\, L_{\mathrm{ren}}(h)\big],
\label{eq:fullloss}
\end{equation}
where $L_{\mathrm{ac}}$ is the acoustic loss of Equation~\eqref{eq:loss}, $\lambda_{\mathrm{ac}}$ its weight, and $\lambda_{\mathrm{vis}}$ is the weight of the visual loss, the term in brackets. Unless stated otherwise, we use $\lambda_{\mathrm{ac}}=1.2$ and $\lambda_{\mathrm{vis}}=100$. We chose these weights, and the factor $0.8$ of the render loss, in a preliminary sweep, and examine the balance between the two losses below.

\begin{figure}[!htbp]\centering
\includegraphics[width=\linewidth,height=0.86\textheight,keepaspectratio]{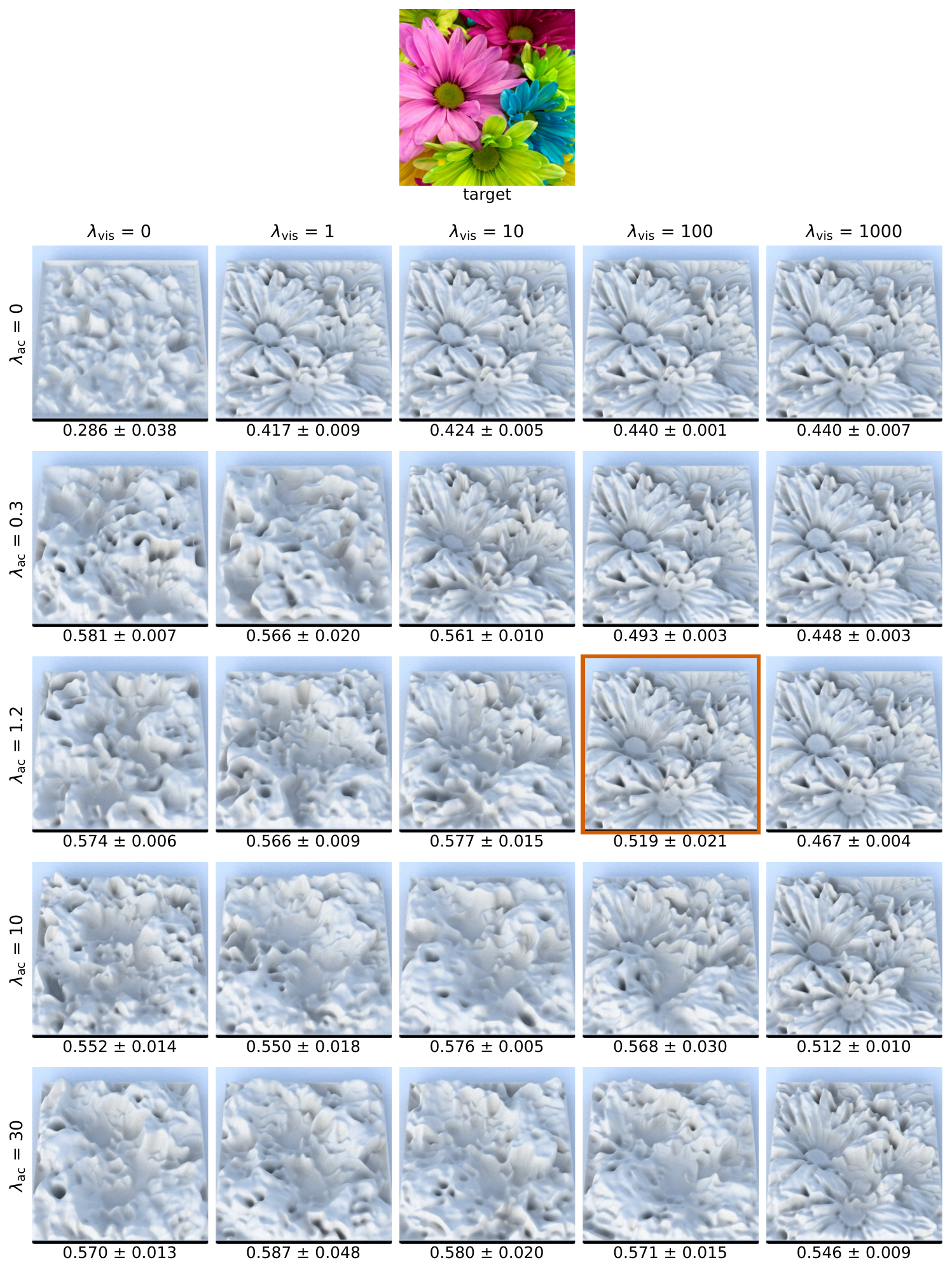}
\caption{Acoustics--Appearance Weights. For the target photograph (Top), we optimize a flat panel with acoustic weight $\lambda_{\mathrm{ac}}$ (rows) and visual weight $\lambda_{\mathrm{vis}}$ (columns), and show renders of the first seed with the mean and standard deviation of $\ddes$ over three seeds below. The orange frame marks the default weights, $\lambda_{\mathrm{ac}}=1.2$ and $\lambda_{\mathrm{vis}}=100$, which we use unless stated otherwise.}
\label{fig:wgrenders}
\end{figure}

Since the two losses compete for the same relief, their weights set a trade-off between appearance and acoustics. We ablate this trade-off with a grid search over the loss weights. With a photograph of flowers as the target, we optimize a flat panel for every combination of seven acoustic weights $\lambda_{\mathrm{ac}}$ from 0 to 30 and eight visual weights $\lambda_{\mathrm{vis}}$ from 0 to 1000, with three seeds each (168 runs). Figure~\ref{fig:wgrenders} shows a $5\times5$ subset of the grid, whose first column and first row contain the single-objective cases. Without either loss ($\lambda_{\mathrm{ac}} = \lambda_{\mathrm{vis}} = 0$), the flat start remains a random relief ($0.29$). With the acoustic loss alone ($\lambda_{\mathrm{vis}}=0$), the relief becomes a texture of bumps with $\ddes$ of $0.55$ to $0.58$. With the visual loss alone ($\lambda_{\mathrm{ac}}=0$), it reproduces the flowers but reaches only a $\ddes$ of $0.42$ to $0.44$. 

Between these extremes, the result depends mainly on the ratio $r=\lambda_{\mathrm{vis}}/\lambda_{\mathrm{ac}}$ of the two weights, with three regimes. For $r\gtrsim80$, which includes the default weights ($r\approx83$), the flowers remain clearly visible, and $\ddes$ lies between $0.44$ and $0.53$. Around $r=30$, the flowers fade, while $\ddes$ rises to between $0.53$ and $0.59$. For $r\leq10$, the relief turns into the texture of the acoustic loss, and $\ddes$ stays within the range of the acoustics-only designs, so a weak visual loss costs no diffusion.

Appearance therefore comes at a moderate acoustic cost. On the ten validation reliefs of Section~\ref{sec:config}, each with a target image of its own, adding the visual loss with the default weights lowers $\ddes$ from $0.565$ to $0.527$.

\section{Hybrid optimization with the BEM solver}\label{sec:hybrid}

The surrogates are fast and accurate, but they remain approximations, and in the adversarial phase (Section~\ref{sec:horizon}), the optimizer exploits their errors instead of acoustically improving the relief. Adjoint optimization through the BEM solver is not prone to this exploitation, but it is computationally expensive. In this section, we therefore evaluate a hybrid approach, in which surrogate-driven design warm-starts the solver, which then refines the relief for a small number of iterations. For the surrogates, adding the neural reparameterization clearly outperformed direct pixel optimization (Section~\ref{sec:config}). Since the optimizer of \citet{chew2025acoustic} optimizes the pixels directly, we also test whether the NR advantage carries over to adjoint optimization.

\begin{figure}[!htbp]\centering
\includegraphics[width=.75\linewidth]{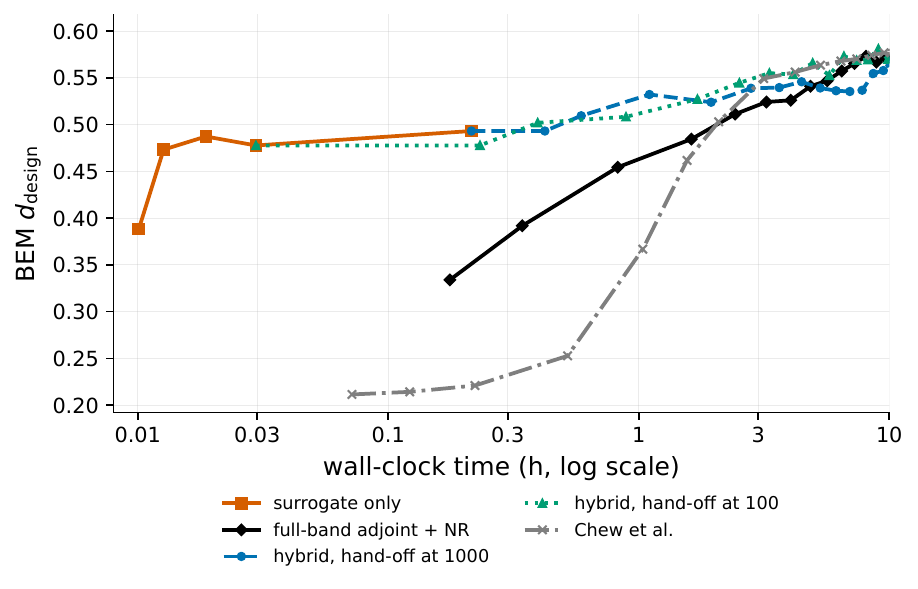}
\caption{Hybrid Optimization. $\ddes$ against wall-clock time, averaged over three runs. All methods start from a flat panel, and the hybrids hand off from the surrogates to full-band adjoint + NR after 1000 or 100 iterations. The surrogates run on a single GPU, and the solver-based methods on 16 CPU cores and a GPU.}
\label{fig:hybrid_budget}
\end{figure}

We design panels for three target images, a mountain, a patchwork and abstract waves, with the full objective of Equation~\eqref{eq:fullloss}, in five ways, all from a flat start. \emph{Surrogate only} is our pipeline, 1000 iterations with the ensemble on a single GPU. \emph{Full-band adjoint + NR} uses the same generator and losses, but takes the acoustic gradient from the adjoint BEM at the center frequency of each of the ten design bands, which costs about ten minutes per iteration on 16 CPU cores and a GPU. \emph{\citeauthor{chew2025acoustic}} is their released optimizer, which optimizes the pixels directly. To keep an iteration short, it solves the forward and the adjoint problem at a single frequency, one band per iteration, sampled between 1 and 3.15\,kHz with a probability proportional to $1/f$, so an iteration takes only about 37 seconds on the same hardware. We keep its settings but run it for 1000 iterations instead of 500, so that it covers the 10 hours of our comparison. Two \emph{hybrids} first run the surrogate pipeline and then continue with full-band adjoint + NR. They hand the generator off after 100 or 1000 surrogate iterations. Every checkpoint is validated with the BEM solver, and we compare the methods at equal wall-clock time (Figure~\ref{fig:hybrid_budget}).

The surrogate pipeline reaches $\ddes=0.493$ in 13 minutes, a value that the solver-based methods need about two hours to match. The hybrids combine both advantages and give the best designs for the first three hours. On average, all methods end level after 10 hours, between $0.56$ and $0.58$. In particular, adjoint optimization in our configuration ($0.575$) ends level with the released optimizer of \citet{chew2025acoustic}, which optimizes the pixels directly ($0.576$). The clear advantage of NR over direct pixel optimization that we found with the surrogates (Section~\ref{sec:config}) therefore does not appear in this comparison with the solver.

\section{Tiling for larger acoustic panels}\label{sec:tiling}

To be effective, diffusers must cover a substantial part of a wall. However, the inputs to our surrogates are reliefs of fixed size $0.6\times0.6\,$m. We overcome this limitation with the observation that two $0.6\,$m panels that diffuse sound well individually also diffuse it well together, as long as they do not form a periodic arrangement \citep{angus2000modulation,cox2006history}. We therefore propose a sliding-window approach to design arbitrarily large panels. 

We cover the panel with overlapping windows of $0.6\times0.6\,$m, pass each window to the surrogates, and take the mean over all windows as the acoustic loss of the panel, whereas the visual loss is computed on the whole panel. With $h$ now denoting the height field of the whole panel at the training pixel size, Equation~\eqref{eq:fullloss} becomes
\begin{equation}
L(h) = \lambda_{\mathrm{ac}}\,\frac{1}{|\mathcal{W}|}\sum_{w\in\mathcal{W}} L_{\mathrm{ac}}(h_w) \;+\; \lambda_{\mathrm{vis}}\,\big[L_{\mathrm{tex}}(h) + 0.8\, L_{\mathrm{ren}}(h)\big],
\label{eq:tiledloss}
\end{equation}
where $h_w$ is the window of $256\times256$ pixels at offset $w$, and the offsets $\mathcal{W}$ are spaced by half a window, so that $5\times5$ windows cover a $1.8\,$m panel. Unless the target image is itself periodic, every window thus has a different target, and optimizing the windows acoustically also optimizes the panel as a whole.

We design panels of $0.6$ and $1.2\,$m for two target images, a cat and flowers, and an additional $1.8\,$m panel for the flowers, all from a flat start with the objective of Equation~\eqref{eq:tiledloss}. We validate every panel with the BEM solver at its full size, not window by window.

Note that $\ddes$ is only comparable between panels of the same size. Since the panels are simulated in the free field, without a wall behind them, larger panels reflect more of the sound specularly than smaller ones. As a reference, we also compute the diffusion of flat plates of the same sizes.

\begin{figure}[!htbp]\centering
\begin{subfigure}[b]{0.32\linewidth}\centering
\includegraphics[width=\linewidth]{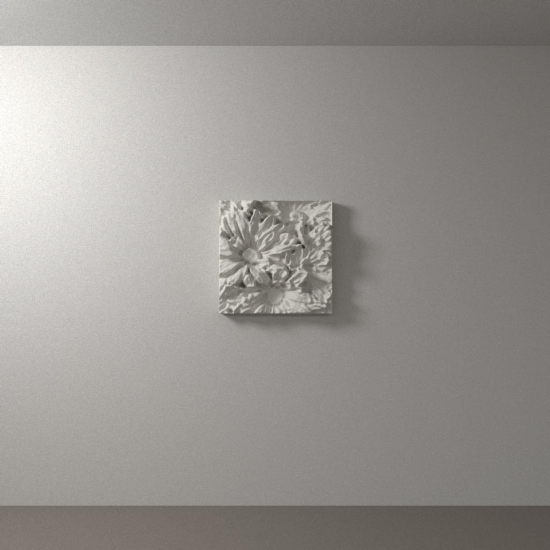}\\[3pt]
\includegraphics[width=\linewidth]{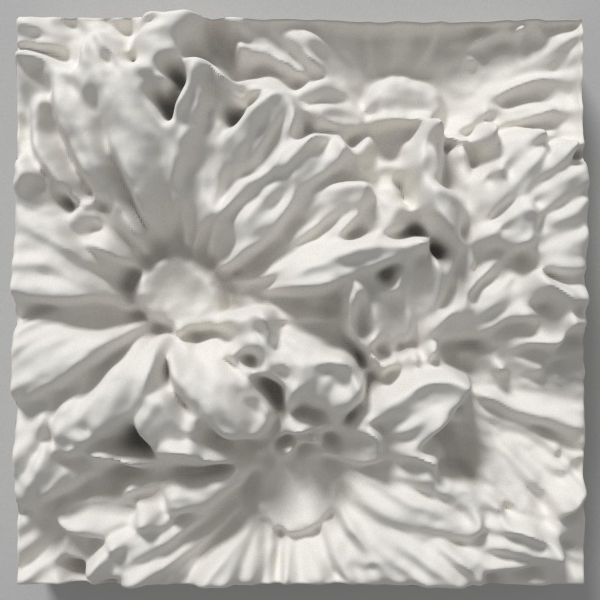}
\caption{$0.6\,$m panel, $\ddes=0.52$}
\end{subfigure}\hfill
\begin{subfigure}[b]{0.32\linewidth}\centering
\includegraphics[width=\linewidth]{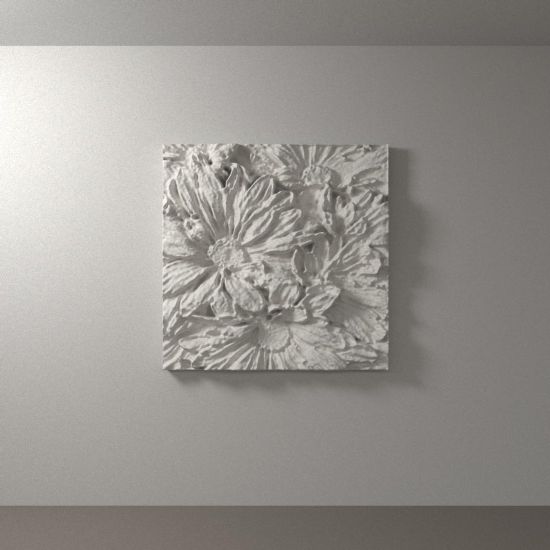}\\[3pt]
\includegraphics[width=\linewidth]{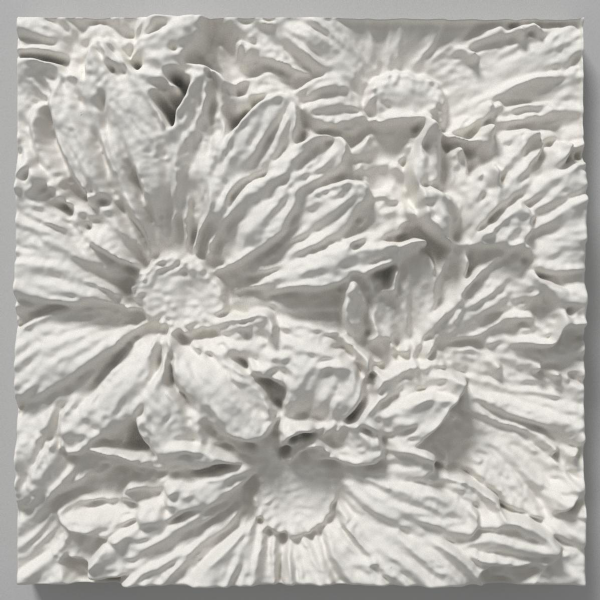}
\caption{$1.2\,$m panel, $\ddes=0.40$}
\end{subfigure}\hfill
\begin{subfigure}[b]{0.32\linewidth}\centering
\includegraphics[width=\linewidth]{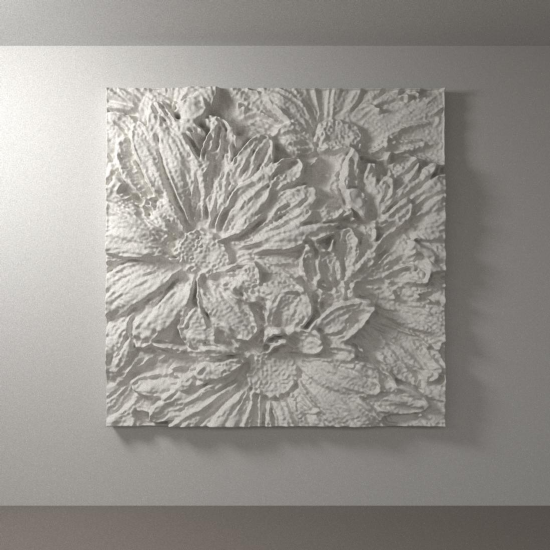}\\[3pt]
\includegraphics[width=\linewidth]{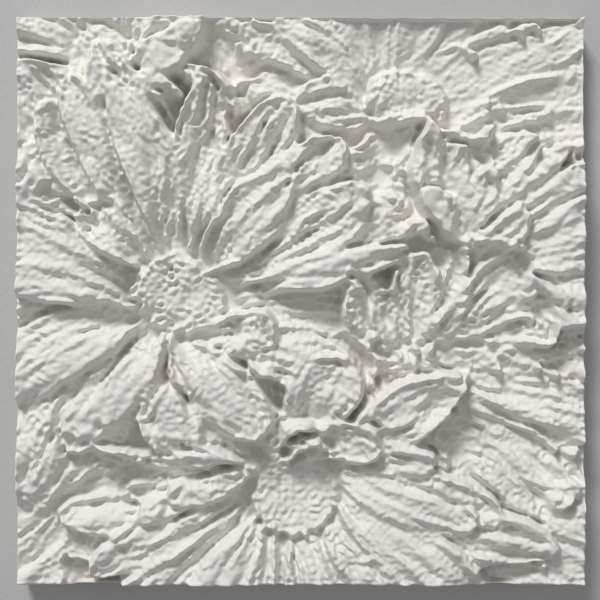}
\caption{$1.8\,$m panel, $\ddes=0.34$}
\end{subfigure}
\caption{Tiled Panels. We optimize for the flowers target of Figure~\ref{fig:wgrenders} at $0.6$, $1.2$ and $1.8\,$m with overlapping $0.6\,$m windows and render each panel on a wall in their true size (Top) and front-on for comparison (Bottom).}
\label{fig:tilingpanels}
\end{figure}

As Figure~\ref{fig:tilingpanels} and Table~\ref{tab:tiling} show, the windowed design keeps most of its acoustic gain as the panels grow. While a flat plate drops from $\ddes=0.210$ at $0.6\,$m to $0.089$ at $1.2\,$m and $0.053$ at $1.8\,$m, the optimized flowers panel reaches $0.515$, $0.398$ and $0.337$. Relative to the flat plate, its normalized diffusion coefficient $d_n$ (Section~\ref{sec:config}) therefore only decreases from $0.39$ to $0.34$ and $0.30$. At every size, the optimized panels also exceed the acoustic performance of the unoptimized image relief, which uses the grayscale target image directly as the height field, by $0.07$ to $0.21$ in $\ddes$. The windowed design also outperforms the usual way of covering a wall with one diffuser design. Repeated $2\times2$, the optimized $0.6\,$m panel loses a third to a half of its advantage over a flat plate, with $d_n$ dropping from $0.43$ to $0.23$ for the cat and from $0.39$ to $0.25$ for the flowers, whereas the windowed designs reach $0.26$ and $0.34$ at the same size.

\begin{table}[!htbp]
\centering\small
\caption{$\ddes$ of each panel at its true size. Image relief: the grayscale target image used directly as the height field. Optimized: 1000 iterations of windowed optimization.}
\label{tab:tiling}
\begin{tabular}{llcccc}
\toprule
size & subject & flat plate & image relief & optimized & gain \\
\midrule
$0.6\,$m & cat     & 0.210 & 0.340 & 0.551 & $+0.211$ \\
         & flowers & 0.210 & 0.446 & 0.515 & $+0.069$ \\
$1.2\,$m & cat     & 0.089 & 0.148 & $0.324$ & $+0.176$ \\
         & flowers & 0.089 & 0.259 & $0.398$ & $+0.139$ \\
$1.8\,$m & flowers & 0.053 & 0.170 & 0.337 & $+0.168$ \\
\bottomrule
\end{tabular}
\end{table}

Note that the BEM validation of a single design, one forward pass over all bands, took 14 minutes at $0.6\,$m, 1.8 hours at $1.2\,$m and 8.7 hours at $1.8\,$m. Assuming that the cost of an optimization iteration grows in the same way, an adjoint optimization of the $1.8\,$m panel would take an estimated 260 days with gradients over all ten design bands for 1000 iterations, compared to about 45 minutes with the surrogates.

\section{Text-prompted design}\label{sec:semantic}

A designer does not always have a target image at hand, and may prefer to describe the desired appearance in words. A text prompt is also less restrictive than a target image. For the prompt \emph{flower}, the optimization is free to choose the type of flower, the number of petals, the composition, and the background, which leaves more room for the acoustic loss. In this section, we therefore use text-to-image models to generate images from such descriptions, while the surrogates steer the design toward high diffusion.

\begin{figure}[!htbp]\centering
\includegraphics[width=\linewidth]{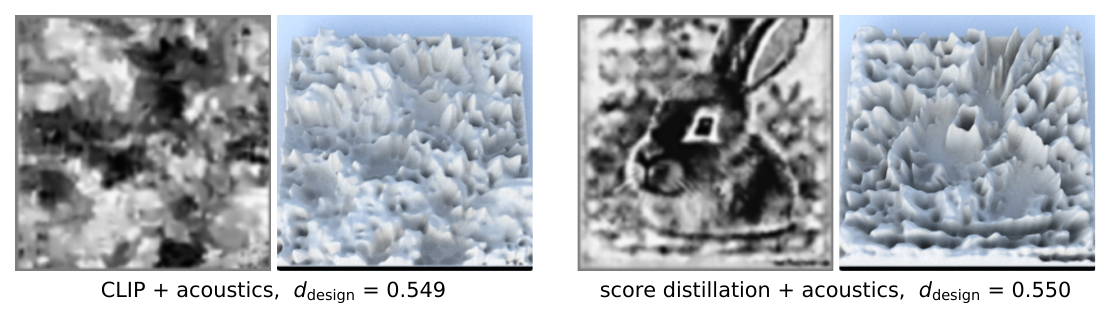}
\caption{CLIP Text Guidance and Score Distillation. Height map and a render of the relief for the prompt \emph{bunny}, optimized with a CLIP text loss and the acoustic loss (Left), and with score distillation of Stable Diffusion 2.1 and acoustic guidance (Right).}
\label{fig:sdsclip}
\end{figure}

In principle, text-based design is already possible with the visual loss of Section~\ref{sec:cooptim}, since CLIP embeds images and text in the same space \citep{radford2021clip} and the target image can be replaced by the prompt. However, this fails because CLIP is a discriminative model and provides no generative image prior of what constitutes a high-quality image, which causes all prompts to collapse into a similar texture of bumps (Figure~\ref{fig:sdsclip}, left).

A text-to-image model provides such a prior. The most common way to use one as a loss is score distillation sampling (SDS) \citep{poole2023dreamfusion}, which iteratively corrects the optimized image so that it becomes more likely under the model's prior, conditioned on the prompt. Since diffusion models are trained to recover clean images from noisy ones, their output can serve directly as this correction, so no gradients through the model are needed. We used SDS with Stable Diffusion 2.1 and steered it towards high diffusion with the gradient of the acoustic loss, as in classifier guidance \citep{dhariwal2021diffusion}. However, in our experiments, SDS raised the acoustic diffusion mainly by roughening the relief into sharp peaks, in which the subject dissolves (Figure~\ref{fig:sdsclip}, right), and it is known to be mode-seeking \citep{wang2023prolificdreamer,xu2024diverse}, which limits the diversity of the resulting designs.

SDS and its variants, such as variational score distillation \citep{wang2023prolificdreamer}, use the diffusion model only as a critic. The alternative is to optimize the initial noise of the generation and to backpropagate through the entire sampling chain, so that the generated image remains likely under the model's prior, conditioned on the prompt \citep{wallace2023doodl,benhamu2024dflow,eyring2024reno}. However, with tens to hundreds of sampling steps, every iteration requires a backward pass through the full chain, which is costly in memory and computation time. Recent distilled models remove this obstacle. They generate high-quality images in only a few steps \citep{salimans2022progressive,sauer2024adversarial}, which makes backpropagating through the whole generation practical \citep{eyring2024reno}.

We use the distilled version of FLUX 3 Image Klein \citep{bfl2026flux3image}, an open text-to-image model based on rectified flow \citep{lipman2023flow,liu2023rectified}. Starting from Gaussian noise $x_0=\epsilon$ in the latent space of its autoencoder, the sampler takes the steps
\begin{equation}
x_{k+1} = x_k + (s_{k+1}-s_k)\,v_\psi(x_k;\,y,\,s_k,\,s_{k+1}),\qquad k=0,\dots,15,
\label{eq:sampler}
\end{equation}
from the noise level $s_0=1$ to $s_{16}=0$, where $v_\psi$ is the velocity that the transformer with weights $\psi$ predicts for the prompt $y$, conditioned on both the current and the next noise level, as the model was distilled to take a few large steps. The decoder of the autoencoder turns $x_{16}$ into an image of $512\times512$ pixels, which we average-pool to the $256\times256$ grid of the relief. We derive the height field $h(\epsilon)$ from this image with the same differentiable mapping as for the photographs of our dataset (Section~\ref{sec:dataset}).

We then minimize the acoustic loss $L_{\mathrm{ac}}(h(\epsilon))$ of Equation~\eqref{eq:loss} over the noise $\epsilon$ by backpropagating through the decoder and all 16 steps of Equation~\eqref{eq:sampler}, using gradient checkpointing \citep{chen2016checkpoint} to fit into the memory of a single GPU with 24\,GB, with a peak of $19.6\,$GiB. We start from the best of 16 random draws, as predicted by the surrogates, and run Adam with a learning rate of $0.02$ for 50 iterations. After every iteration, we renormalize $\epsilon$ to zero mean and unit variance so it remains a valid draw of the Gaussian noise the model was trained on. An optimization run takes about 10 minutes on an NVIDIA RTX 3090, 4.4 minutes on an RTX 4090, 3.5 minutes on an RTX 5090, and 2.8 minutes on an RTX PRO 6000 Blackwell.

\begin{figure}[!htbp]\centering
\includegraphics[width=\linewidth]{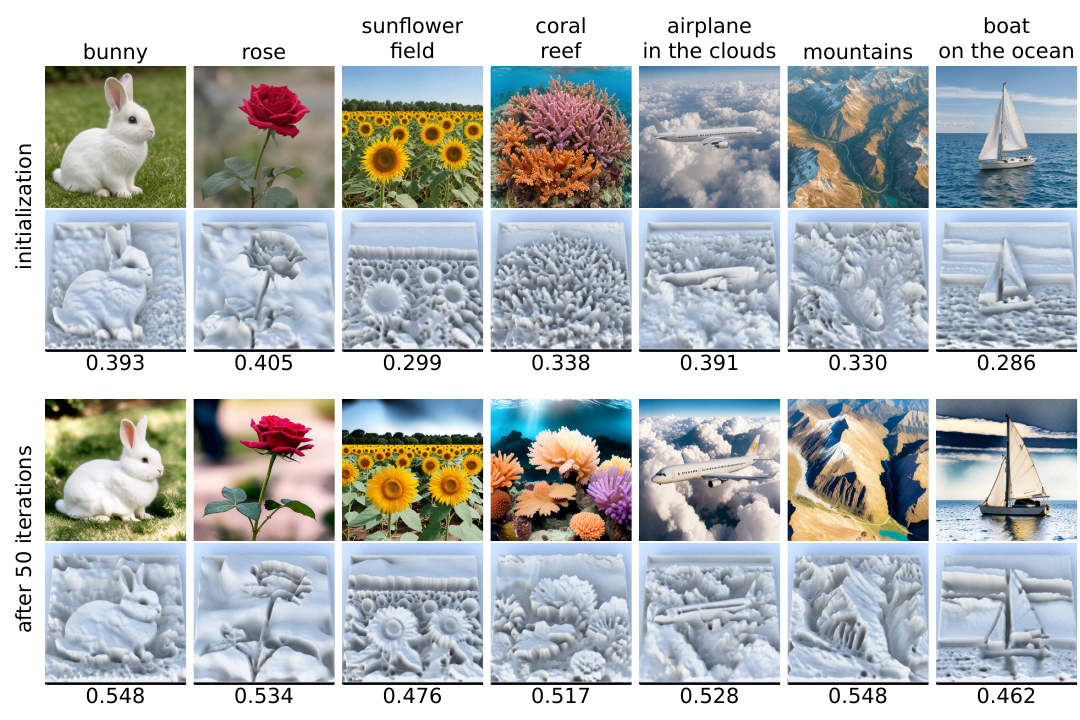}
\caption{Text-prompted Designs. For each of the seven prompts, we show the initialization, the best of 16 random draws of the text-to-image model (Top), and the design after optimizing its starting noise for 50 iterations (Bottom). Each column shows the generated image and a render of the relief.}
\label{fig:noiseoptgallery}
\end{figure}

We evaluate 21 prompts, seven of which are shown in Figure~\ref{fig:noiseoptgallery}, and validate every relief with the BEM solver. Over the 21 prompts, simply drawing 16 random samples and keeping the one with the highest predicted diffusion yields $\ddes=0.348$ on average, and 50 iterations of noise optimization raise it to $0.498$, with gains between $0.09$ and $0.28$ for every prompt. Rather than adding texture to the images, like the CLIP and SDS experiments did, this optimization semantically changes the content of the images: the coral grows into a reef of distinct round colonies, the airplane becomes larger and flies through denser clouds, the mountains turn into a single large face above a valley with a lake, and a bank of dark clouds appears behind the boat.

\begin{figure}[!htbp]\centering
\includegraphics[width=\linewidth]{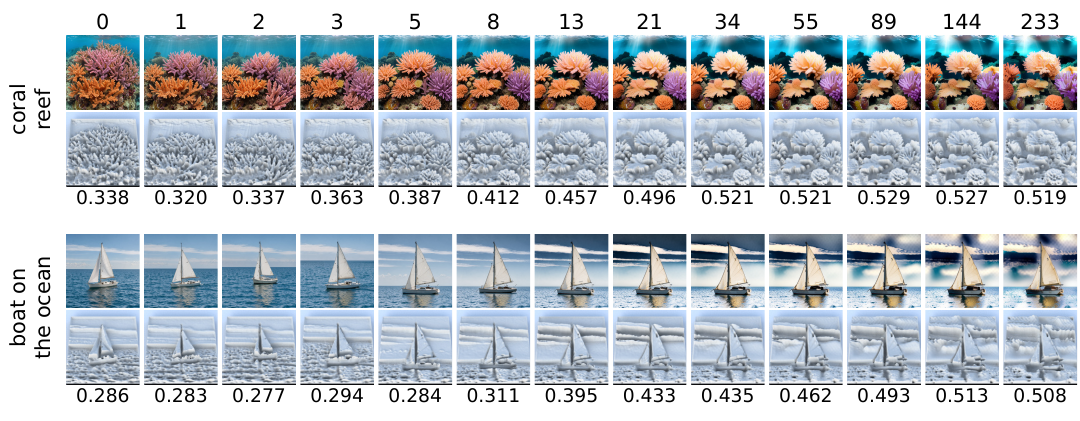}
\caption{Optimization Trajectories. We show two designs over optimization iterations, with the generated image (Top) and a render of the relief with $\ddes$ from the BEM solver (Bottom).}
\label{fig:noiseopttraj}
\end{figure}

Figure~\ref{fig:noiseopttraj} shows how the optimization behaves over the iterations for two designs, validated with the BEM solver at iterations that follow the Fibonacci sequence. The diffusion of the coral reef levels off at $\ddes\approx0.52$ after 34 iterations, while the boat keeps gaining until about 144 iterations, where it reaches $0.513$. Longer runs, however, degrade the images, and blocky patches appear after about 89 iterations. We therefore stop after 50 iterations, as a compromise between diffusion and image quality.

To test noise optimization at scale, we apply it to all 80 object classes of the COCO dataset \citep{lin2014coco}, with the prompt \emph{``Photograph of a [class] in the center of the frame, the whole [class] clearly visible, a simple background, soft natural light''}. The diffusion rises from $0.352$ to $0.493$ on average and improves for every class except the television ($-0.03$). The gains are smallest for objects with large flat faces, such as a keyboard ($+0.004$), and largest, up to $0.27$, where it adds texture to the background, as for a banana.

\begin{figure}[!htbp]\centering
\includegraphics[width=\linewidth]{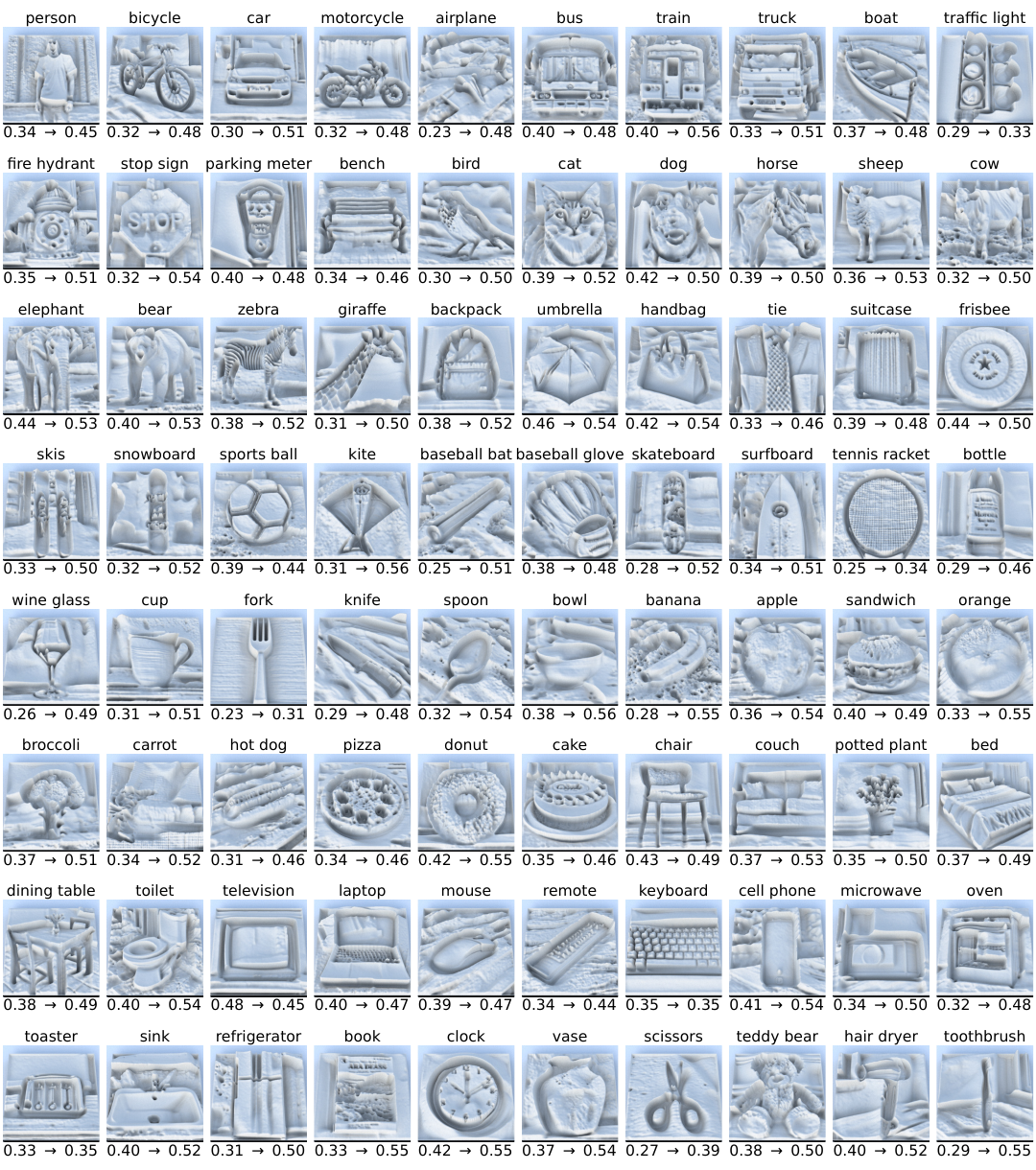}
\caption{COCO Classes. For each of the 80 object classes of COCO, we show a render of the relief after optimizing the starting noise for 50 iterations, with $\ddes$ of the best of 16 draws and after the optimization below.}
\label{fig:noiseoptcoco}
\end{figure}

\section{Fabrication-ready design}\label{sec:fabrication}

\begin{figure}[!htbp]\centering
\includegraphics[width=\linewidth]{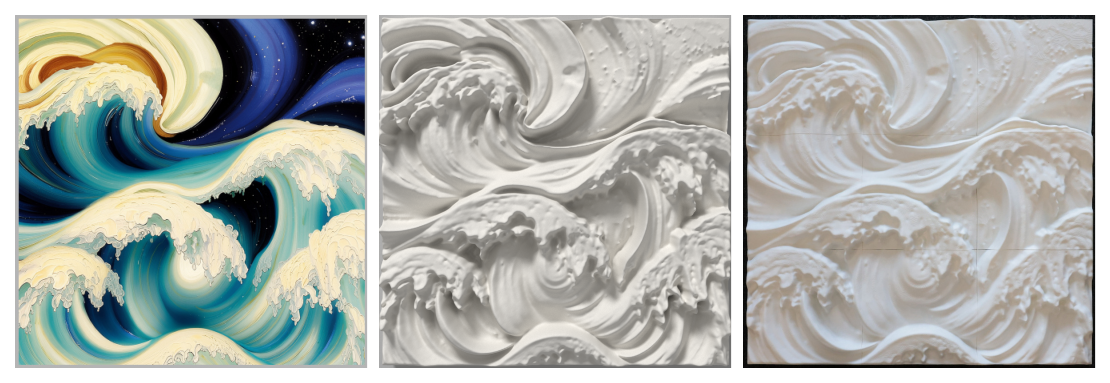}
\caption{Printed Panel. We show the image generated for the prompt (Left), a render of the $1\,$m relief (Middle), and a photograph of the panel printed in nine pieces (Right).}
\label{fig:fabrication}
\end{figure}

To show that our designs can be fabricated, we combine text-prompted design (Section~\ref{sec:semantic}) with tiling (Section~\ref{sec:tiling}) to design a panel of $1\times1\,$m for the prompt \emph{``an original painting where a swirling starry sky and curling ocean waves with clawed foam melt into one rhythm of wavy lines, combined styles of Van Gogh and Hokusai, thick impasto brushstrokes''}. We run the optimization for 100 iterations. The optimization takes 22 minutes on an RTX 5090. The final panel reaches $\ddes=0.435$, compared to $0.111$ for a flat plate of the same size. For printing, we split the panel into nine pieces of about $34\times34\,$cm that fit the build plate of a Bambu Lab H2D, and print them in PLA (Figure~\ref{fig:fabrication}).

\section{Discussion and conclusion}\label{sec:conclusion}

In this paper, we replaced the BEM solver in the design loop of Acoustic Reliefs with neural surrogates. Trained on a dataset of 50k reliefs, an ensemble of a ViT, an FNO, and a ResNet predicts the design-band diffusion coefficient $\ddes$ of unseen reliefs with $R^2=0.975$. Combined with NR, it raises the solver-validated diffusion of each of 200 held-out reliefs from $0.31$ to $0.57$ on average. Building on the surrogates, we developed tiling for panels of arbitrary size and text-prompted design through noise optimization.

The surrogates amortize the cost of the solver over many designs. Labeling the dataset takes about 200k core-hours and training the ensemble about 19 GPU-hours, but this is a one-time computation that runs unattended in the background. In return, the cost per design drops by one to two orders of magnitude, from 5 to 6 hours on 16 CPU cores and a GPU, to a few minutes on a single GPU, for any target image or text prompt. Comparing configurations of the method becomes affordable as well: the 330 runs of the ablation in Section~\ref{sec:config} took 15 GPU-hours with the surrogates, about 120 times less than with the solver in the loop. The surrogates are therefore also a tool for developing design methods around differentiable solvers, where only the promising extensions need to be run with the solver.

One limitation is that our dataset fixes the size of the panels to $0.6\times0.6\,$m and the depth of the reliefs to $\pm7\,$cm. At this size, the relief has little influence below 500\,Hz, where the wavelength exceeds the width of the panel, which is a physical limit of shallow reliefs rather than of the optimization \citep{cox2016acoustic}. While we addressed the fixed size with tiling, each window still covers only $0.6\,$m, so the acoustic loss provides no signal to improve the diffusion below 500\,Hz or to add the larger features that would affect these frequencies. Alternatively, discretization-invariant neural operators such as the FNO \citep{li2021fno}, trained on reliefs of varying size, depth, and material and conditioned on these parameters, could predict the diffusion of a full panel directly. Such a surrogate would also cover the frequencies below 500\,Hz, but generating the training data would be considerably more expensive, since the cost of the BEM solver grows quickly with the size of the panel (Section~\ref{sec:tiling}). Instead of optimizing each relief by gradient descent, the dataset could also be used to fine-tune an image diffusion model that generates reliefs directly, conditioned on the desired diffusion coefficients, similar to conditional generative models in structural design \citep{maze2023topodiff,balmer2024bridges}.

\section*{Acknowledgments}
This research did not receive any specific grant from funding agencies in the public, commercial, or not-for-profit sectors. The computations were performed on the Euler cluster of ETH Z\"urich. We used Claude (Anthropic) to draft and revise parts of the text and to improve its readability; the authors reviewed and edited all content and take full responsibility for it.

\newpage
\bibliographystyle{elsarticle-num-names}
\bibliography{refs}
\end{document}